\documentclass[11pt]{article}
\usepackage[margin=1in]{geometry}
\usepackage[T1]{fontenc}
\usepackage{lmodern}
\usepackage{amsmath,amssymb}
\usepackage{graphicx}
\usepackage{booktabs}
\usepackage{multirow}
\usepackage{authblk}
\usepackage{cite}
\usepackage{url}
\usepackage{xurl}
\usepackage[font=small,labelfont=bf]{caption}
\usepackage[hidelinks]{hyperref}
\graphicspath{{figs/}}
\title{Finding CAD Parts from Pictures:\\ A Training-Free Benchmark of Open Image Encoders}
\author[1]{Vidit Bhatnagar}
\author[1]{Jayanta Basak}
\author[2]{Debashis Guha}
\affil[1]{FutureCraft\\ \texttt{vidit.bhatnagar@futurecraft.tech}, \texttt{jayanta.basak@futurecraft.tech}}
\affil[2]{SP Jain School of Global Management\\ \texttt{debashis.guha@spjain.org}}
\date{December 2026}

\begin{document}
\maketitle

\begin{abstract}
When a part's exact geometry is not available, because the file is a mesh, or the user has a photograph, a screenshot or a 3D scan, a CAD library can only be searched by how parts look. We ask how far open image encoders go at this without any training, using a benchmark with known answers built on a 400-part library and on public real data. The retrieval method is deliberately simple and close to OSCAR's: render every library part, embed the renders with a frozen encoder and rank parts by their best-matching view; the contribution is the benchmark and what it shows. Unseen views drawn like the library reach the top five 93--97\% of the time (chance 1.25\%), but pictures from another renderer only 38--63\%, and the gap is mostly a viewpoint gap: edge-on views, which the library never shows, score 17--37\%. Rendering the library from 30 angles in two styles adds 15--22 points for unseen angles, yet a renderer that drew none of the library still costs 25 points on rotated parts. Pictures carry no scale, so size has to come from CAD facts: a rough size of the part lifts pictures from unseen angles to 97\% top five. Without training, 92\% of real T-LESS objects find their part in the top five among the dataset's 30 parts (chance 16.7\%) and 81--84\% among 430 parts; 84\% do when an open-vocabulary detector boxes them in cluttered photographs; 90\% of real Topex photographs find their part, and 29 of 30 real 3D scans do once a size measured on the scan narrows the library, a feasibility test on 30 objects. Saying ``no close match'' remains open: SigLIP~2's top score separates absent parts at an AUROC of 0.90, a learned combination 0.94, and fusing encoders by rank drops it to 0.77. Every number is traceable to a stored run, with paired tests for the main comparisons.
\end{abstract}


\section{Introduction}
A CAD library holds exact solids, but the people who search it often do not. A supplier sends a mesh; a field engineer photographs a worn part; a buyer has a screenshot from a catalogue; a scanner returns a point cloud. For these inputs the exact geometry that a B-rep search uses~\cite{pg1} does not exist, and the library has to be searched by appearance. Open image encoders such as CLIP~\cite{radford2021clip}, SigLIP~2~\cite{tschannen2025siglip2} and DINOv2~\cite{oquab2023dinov2} make this possible without training: render each library part, embed the renders, and compare a query picture with them.

Two difficulties are specific to CAD. Library renders are flat, untextured drawings from a few fixed angles, while query pictures come from other renderers, cameras and angles. And a picture has no scale, while parts in a catalogue often differ only in size. This paper measures both on a benchmark with known answers, and measures what library-side fixes and CAD facts recover.

\textbf{Claim.} When exact geometry is not available, open image encoders can find CAD parts without training. The gap between library renders and outside pictures is mostly a viewpoint gap, library-side rendering closes part of it, and size has to come from CAD facts because pictures carry no scale.

\textbf{What is new.} The retrieval pipeline has the same shape as OSCAR's~\cite{pulli2026oscar}, a training-free method that renders database models from several views and ranks them for a query image with CLIP and DINOv2: render the library, embed with frozen encoders, match by similarity. We do not claim a new retrieval method. The contribution is a controlled benchmark for mechanical parts, with unseen views, another renderer, edge-on views, 27 picture changes, partial views, lookalikes and no-match queries, extended to real photographs, cluttered scenes, real scans and a public benchmark, and the findings it supports:
\begin{itemize}
\item the render-to-picture gap is mostly a viewpoint gap, which more library angles narrow for unseen angles but not for an unseen renderer (Sections~\ref{sec:round1} and~\ref{sec:round2});
\item size must come from CAD facts, and a rough size recovers first place that no encoder can (Section~\ref{sec:size});
\item real photographs score about as well as pictures from unseen angles, real scans are found once a size measured on the scan narrows the library, and visibility matters far more than clutter (Sections~\ref{sec:photos} to~\ref{sec:scans});
\item saying ``no close match'' is the open problem, and fusing encoders makes it worse (Section~\ref{sec:nomatch});
\item what storing pictures costs, and where it can be cut (Section~\ref{sec:storage}).
\end{itemize}

\textbf{Companion papers.} This paper is one of three companion papers. A companion paper studies exact-geometry retrieval from B-rep files~\cite{pg1}; a third describes the retrieval layer that combines pictures with exact geometry and a language interface, and reports the results of fusing pictures with pieces~\cite{pg3}. Each reports its own experiments.

\section{Related Work}
\textbf{Retrieval of 3D models from pictures.} Multi-view CNNs describe a shape by rendered views~\cite{su2015mvcnn}. CADSketchNet~\cite{manda2021cadsketchnet} retrieves CAD models from sketches and GenCAD~\cite{alam2024gencad} generates CAD from images through a contrastive image--CAD embedding. OSCAR~\cite{pulli2026oscar} is closest to this work: a training-free method that renders database models from several views and captions them, then, for a query image and a prompt, detects the object, filters candidates by CLIP embeddings of the captions and refines them by DINOv2 image similarity; it is evaluated on MI3DOR and YCB-V objects. OrthoCAD-322K~\cite{orthocad2026} matches orthographic drawings to models, and Blueprint2CAD~\cite{valverde2026blueprint2cad} matches drawings to renders of Zero-to-CAD parts. Our pipeline is simpler, matching the query directly against the renders, and we keep it fixed while varying the library, the queries and the encoders, which earlier work did not isolate for mechanical parts.

\textbf{Real pictures of mechanical parts.} Real photographs paired with CAD models are scarce. T-LESS~\cite{hodan2017tless} provides 30 texture-less industrial objects with CAD models, real test photographs and reconstructed meshes; Topex-Printer~\cite{ritter2023topex} provides 102 machine parts with CAD renders and real photographs, and studies unsupervised domain adaptation. The Mechanical Components Benchmark (MCB)~\cite{kim2020mcb} provides labelled meshes for classification and retrieval, with results for trained 3D methods.

\textbf{Encoders and detectors.} CLIP~\cite{radford2021clip}, in the OpenCLIP version~\cite{ilharco2021openclip} trained on LAION-2B, the English part of LAION-5B~\cite{schuhmann2022laion}, and SigLIP~2~\cite{tschannen2025siglip2} align images with text; DINOv2~\cite{oquab2023dinov2} is self-supervised on images; Nomic Embed Vision~\cite{nussbaum2024nomic} shares one space with a text model. OWLv2~\cite{minderer2023owlv2} detects objects from text prompts. Telling a missing part from a present one is a form of out-of-distribution detection~\cite{yang2021ood}, which retrieval benchmarks rarely evaluate.

\section{Pipeline}\label{sec:pipeline}
\textbf{Library pictures.} Each library part has the dataset's own 8 renders. Library-side rendering adds our renders from 30 angles spread evenly on a sphere (Fibonacci) in two styles, a grey CAD-viewer style and a brown style like the dataset's, both orthographic with crease lines on white, and 60 half-part tiles per part (15 angles $\times$ 4 sides) for partial pictures.

\textbf{Query preparation.} A query picture may be auto-cropped to the part, using the border colour as background; the crop is skipped when the background is busy.

\textbf{Matching.} Vectors are L2-normalised and compared by cosine similarity. A single query picture scores each part by its best single library picture. A query with several views $e_1\ldots e_{12}$, such as a rendered mesh, scores part $P$ with views $f_{P,1}\ldots f_{P,12}$ by the view-set similarity $S(Q,P)=\frac{1}{12}\sum_v\max_u\langle e_v,f_{P,u}\rangle$.

\textbf{Fusion.} Two encoders can be fused by standardising each one's part scores per query and adding them.

\textbf{Size from CAD facts.} The library knows each part's exact box. When a query comes with a rough size (three sorted sides), only parts within 15\% on every side are kept before ranking.

\textbf{No close match.} A query whose part is absent should be flagged. We score it by the top similarity, and by a logistic model over two encoders' top scores, their margins over the second part and whether they agree.

\section{Benchmark}\label{sec:bench}
\textbf{Library and queries.} The library is 400 Zero-to-CAD parts~\cite{ataei2026zerotocad} (294 STEP, 34 IGES, 57 STL and 15 OBJ files), with 30 more parts held out as no-match queries; the chance of the right part in the top five is 1.25\%. The first round's library holds the dataset's 8 renders per part. Queries are: \emph{unseen views}, each of the dataset's renders left out of the library in turn (3,200); \emph{another renderer}, our grey renders from 12 views of the 48 library parts in an earlier 50-part sample, each rendered from four files, namely the dataset's own STEP and STL files, an IGES file written from the STEP by OpenCASCADE and an OBJ file written from the STL by trimesh (576 queries per format, 2,304 in all), including four edge-on views; \emph{rotated parts}, the same 48 parts rotated and drawn by our renderer from 12 views (576); \emph{picture changes}, 2 views of each of the 400 parts under 27 changes of ten kinds (noise, blur, JPEG compression, low light, greyscale, cluttered background, in-plane rotation, scale, crop and occlusion, at one to three levels each; 21,600); \emph{no match}, 240 pictures of the 30 held-out parts; and 12 views of half of one part. \emph{Same family}, the share of the top five from the query's family, is measured on the unseen views. With 120 renders of the two sample parts that are not in the library, the first round embeds 28,052 pictures. The second round adds 79,652 library-side pictures: 25,800 renders from 30 angles in two styles, 25,800 half-part tiles and auto-cropped copies of the 28,052 first-round pictures.

\textbf{Real data.} \emph{T-LESS}: the 30 CAD models are rendered with our renderer, and every object at least 10\% visible in the 1,000 BOP 2019 test photographs is cropped with its ground-truth box, as a plain crop and as a cut-out on white from its visible mask (6,637 objects); they are searched among the 30 parts (chance of top five 16.7\%) and among 430 parts, where the renders of our 400 library parts act as distractors (1.2\%). \emph{Cluttered scenes}: the same photographs without ground-truth boxes, boxed by OWLv2. \emph{Topex-Printer}: 6,146 real photographs of 102 parts against the dataset's 32 CAD renders per part (4.9\%). \emph{Scans}: the 30 T-LESS meshes reconstructed from real RGB-D scans, searched as STL files among 2,030 parts (the 30 T-LESS models and 2,000 Zero-to-CAD parts). \emph{MCB}: the test splits of Dataset A (11,716 meshes, 68 classes) and B (3,587 meshes, 25 classes), rendered from 12 views and searched within each split.

\textbf{Encoders and measures.} CLIP ViT-B/32 from OpenCLIP~\cite{ilharco2021openclip} (trained on LAION-2B), SigLIP~2 base, DINOv2 base (and small in the first round) and Nomic Embed Vision v1.5, all frozen. Hit@$k$ is the share of queries with the right part in the top $k$. Intervals are 95\% bootstraps that resample whole parts, because the views of one part are not independent; paired comparisons use the exact McNemar test. No query picture is in the index. Embeddings ran on one T4 GPU (6.8 to 8.1\,ms per picture).

\section{Results}\label{sec:results}
\subsection{First round: four encoders, the library's own renders}\label{sec:round1}
Table~\ref{tab:round1} shows the first round. With the library's own rendering style, every encoder finds an unseen view in the top five 93.6 to 96.7\% of the time (SigLIP~2 0.967, interval 0.956 to 0.977); SigLIP~2 and CLIP are statistically tied ($p=0.85$), and SigLIP~2 beats DINOv2-B ($p=0.010$). Matching against each part's best view beats one averaged vector per part for every encoder but CLIP. Families gather only loosely: 35 to 38\% of the top five come from the query's family, against 7\% by chance.

\begin{table}[t]
\caption{First round on the 400-part library (dataset renders only): hit@5, and no-match AUROC on 240 pictures of absent parts.}
\label{tab:round1}
\centering\small
\begin{tabular}{lrcccc}
\toprule
Test & Queries & SigLIP 2 & CLIP B/32 & DINOv2-B & DINOv2-S\\
\midrule
Unseen view, same renderer & 3,200 & \textbf{0.967} & 0.966 & 0.957 & 0.936\\
\quad one averaged vector per part & 3,200 & 0.957 & 0.968 & 0.932 & 0.897\\
Same family in top five (chance 0.07) & 1,392 & 0.378 & 0.359 & 0.352 & 0.349\\
No close match, AUROC & 240 & \textbf{0.897} & 0.886 & 0.856 & 0.826\\
\bottomrule
\end{tabular}
\end{table}

\begin{figure}[t]
\centering
\includegraphics[width=\textwidth]{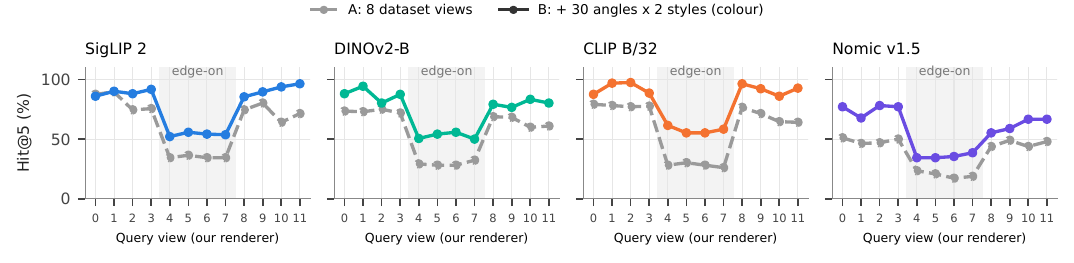}
\caption{Top five by query view for pictures from our renderer. Dashed: the library holds the dataset's 8 views (A), so the queries come from another renderer; solid: plus our renders from 30 angles in two styles (B), so the queries are unseen angles of the library's renderer. Edge-on views (4--7) have no counterpart among the dataset's corner views.}
\label{fig:perview}
\end{figure}

Pictures from another renderer are the real gap (Table~\ref{tab:round2}, configuration A): 55 to 63\% top five for the first round's encoders and 38\% for Nomic. Fig.~\ref{fig:perview} traces most of it to viewpoint rather than style. The library's renders are corner views; the four edge-on views of the other renderer have no counterpart and score 17 to 37\%, while its other views score 43 to 90\%. The encoders also fail differently: DINOv2 holds up best under blur, clutter and crops, SigLIP~2 under rotation, small parts, another renderer and no-match queries. With only 30\% of a part visible, the right part reaches the top five 17 to 32\% of the time.

\subsection{Second round: closing the gaps on the library side}\label{sec:round2}
\begin{figure}[t]
\centering
\includegraphics[width=\textwidth]{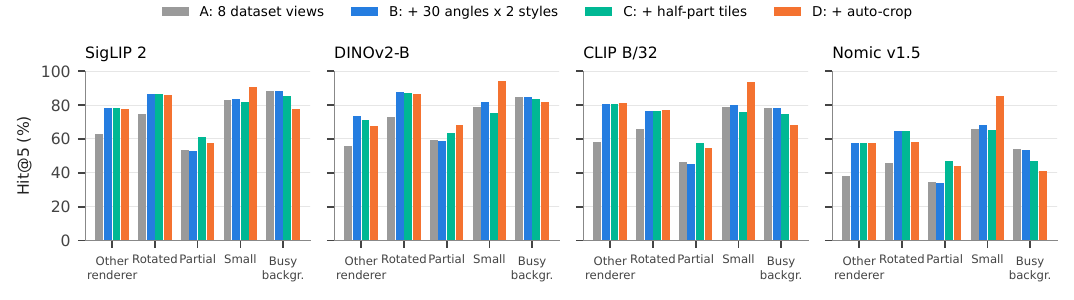}
\caption{Each library-side change helps some pictures and hurts others (hit@5; configurations A to D of Table~\ref{tab:round2}).}
\label{fig:imgv2}
\end{figure}

The second round changes only the library and how a query is prepared, and reruns every first-round query (Table~\ref{tab:round2}, Fig.~\ref{fig:imgv2}): A is the dataset's 8 views; B adds our renders from 30 angles in two styles (68 pictures per part); C adds the half-part tiles; D auto-crops every query with a plain border; F fuses SigLIP~2 and DINOv2.

\begin{table}[t]
\caption{Second round: hit@5 on the 400-part library. Picture changes are pooled over their levels; ``other renderer'' pools the renders from four file formats (2,304 queries). In configurations B to F these queries share the library's renderer and test unseen angles only.}
\label{tab:round2}
\centering\footnotesize
\begin{tabular}{llcccccccc}
\toprule
Encoder & Cfg & Unseen & Other rend. & Rotated & Blur & Busy bg. & Small & Partial & AUROC\\
\midrule
\multirow{4}{*}{SigLIP 2} & A & 0.967 & 0.631 & 0.748 & 0.703 & 0.886 & 0.830 & 0.532 & 0.897\\
 & B & 0.973 & 0.780 & 0.863 & 0.666 & 0.885 & 0.839 & 0.528 & 0.902\\
 & C & 0.972 & 0.780 & 0.863 & 0.587 & 0.852 & 0.816 & 0.609 & 0.902\\
 & D & 0.978 & 0.775 & 0.859 & 0.640 & 0.778 & 0.906 & 0.575 & 0.887\\
\midrule
\multirow{4}{*}{DINOv2-B} & A & 0.957 & 0.557 & 0.727 & 0.824 & 0.845 & 0.787 & 0.595 & 0.856\\
 & B & 0.965 & 0.733 & 0.875 & 0.848 & 0.849 & 0.820 & 0.588 & 0.868\\
 & C & 0.963 & 0.710 & 0.873 & 0.820 & 0.839 & 0.751 & 0.636 & 0.868\\
 & D & 0.981 & 0.678 & 0.863 & 0.791 & 0.819 & 0.945 & 0.681 & 0.885\\
\midrule
\multirow{4}{*}{CLIP B/32} & A & 0.966 & 0.584 & 0.661 & 0.739 & 0.782 & 0.786 & 0.464 & 0.886\\
 & B & 0.972 & 0.806 & 0.764 & 0.746 & 0.782 & 0.801 & 0.452 & 0.888\\
 & C & 0.971 & 0.804 & 0.764 & 0.732 & 0.750 & 0.761 & 0.574 & 0.888\\
 & D & 0.982 & 0.814 & 0.771 & 0.740 & 0.683 & 0.938 & 0.545 & 0.889\\
\midrule
\multirow{4}{*}{Nomic v1.5} & A & 0.931 & 0.382 & 0.458 & 0.681 & 0.541 & 0.658 & 0.348 & 0.863\\
 & B & 0.945 & 0.575 & 0.648 & 0.688 & 0.535 & 0.682 & 0.338 & 0.867\\
 & C & 0.942 & 0.577 & 0.648 & 0.655 & 0.472 & 0.653 & 0.470 & 0.867\\
 & D & 0.946 & 0.578 & 0.585 & 0.622 & 0.413 & 0.851 & 0.440 & 0.869\\
\midrule
\multirow{2}{*}{SigLIP 2 + DINOv2} & F on C & 0.983 & 0.786 & 0.901 & 0.782 & 0.897 & 0.861 & 0.693 & 0.772\\
 & F on D & 0.992 & 0.773 & 0.898 & 0.779 & 0.856 & 0.953 & 0.695 & 0.768\\
\bottomrule
\end{tabular}
\end{table}

\textbf{More library angles is the most effective single change.} Pictures from our renderer gain 15 to 22 points for every encoder as they change from another renderer's pictures (A) to unseen angles of the library's renderer (B) (SigLIP~2 0.631 to 0.780, CLIP 0.584 to 0.806, DINOv2 0.557 to 0.733, Nomic 0.382 to 0.575; McNemar $p<10^{-50}$ in each case), rotated parts gain 10 to 19 points, and the one cost is SigLIP~2 on blurred pictures (0.703 to 0.666). The edge-on views gain most (Fig.~\ref{fig:perview}). One caveat limits what this shows: from configuration B on, the library holds our own grey renders, and the other-renderer queries are our grey renders from other angles, so B to D measure unseen angles of the same renderer.

\textbf{An unseen renderer still costs 25 points.} To measure an unseen renderer, rotated whole parts of a 19,995-part Zero-to-CAD library were searched with DINOv2 view-sets drawn by a second renderer that drew none of the library. The top five fell from 82.9\% with the library's renderer to 57.7\%, a loss of 25 points, and from 93.2\% to 74.1\% at 5,000 parts; among 38,777 real Fusion~360 designs~\cite{willis2021fusion} the loss was 12 points (75.7\% to 63.7\%). This is the cross-renderer figure: more library angles close the viewpoint part of the gap, not the style part.

\textbf{Tiles help partial pictures; auto-crop helps small parts.} With only 30\% of a part visible, half-part tiles raise the top five from 0.173 to 0.353 for CLIP and from 0.241 to 0.393 for SigLIP~2 ($p<10^{-12}$), at a cost on small parts and busy backgrounds, where tiles create near-matches for clutter. Auto-crop lifts pictures in which the part is small (DINOv2 0.787 to 0.945, CLIP 0.786 to 0.938; $p<10^{-27}$) but picks up clutter on busy backgrounds (SigLIP~2 0.886 to 0.778).

\textbf{Fusion ranks best.} SigLIP~2 plus DINOv2 reaches 0.992 on unseen views and 0.695 on partial views, the best of any setting, but at a cost to the no-match decision (Section~\ref{sec:nomatch}). The share of same-family parts in the top five stays at 0.34 to 0.38 in every configuration, so family similarity depends on the encoder, not on the library. Nomic is the weakest encoder in every test.

\subsection{Size has to come from CAD facts}\label{sec:size}
A picture has no scale, so parts that differ only in size cannot be separated by any encoder. To measure what a size buys, each picture query was given a rough size of all three sides, each with up to 10\% error, and only library parts within 15\% were kept (Table~\ref{tab:size}). The right part survived the filter in every query, a median of 5 to 7 candidates remained, and first place for pictures from unseen angles rose from 0.586 to 0.868 for SigLIP~2, with the top five at 0.969. A single largest dimension helps less (first place 0.586 to 0.723), because many parts share a similar length. The same holds for rendered pictures of half parts cut through their faces among 19,995 Zero-to-CAD parts: DINOv2 view-sets put 28.7\% in the top five, and 72.7\% once the size fact narrows the library (42.0\% and 87.4\% among 5,000 parts).

\begin{table}[t]
\caption{Pictures with a rough size of the part (400-part library, configuration B).}
\label{tab:size}
\centering\small
\begin{tabular}{lcccc}
\toprule
Picture query & First, picture & First, + size & Top five, picture & Top five, + size\\
\midrule
Unseen dataset view, SigLIP 2 & 0.911 & 0.971 & 0.973 & 0.998\\
Unseen angle, SigLIP 2 & 0.586 & 0.868 & 0.780 & 0.969\\
Unseen angle, DINOv2-B & 0.614 & 0.862 & 0.733 & 0.969\\
\bottomrule
\end{tabular}
\end{table}

\subsection{Saying ``no close match''}\label{sec:nomatch}
\begin{figure}[t]
\centering
\includegraphics[width=0.75\textwidth]{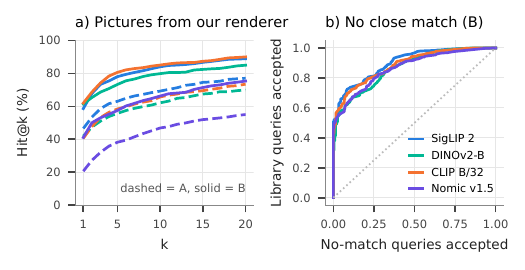}
\caption{(a) Pictures from our renderer: hit@$k$ with the dataset's views (A, dashed; another renderer) and with 30 more angles in two styles (B, solid; unseen angles of the library's renderer). (b) No close match in configuration B: share of library queries accepted against share of absent-part queries accepted, as the threshold moves.}
\label{fig:roc}
\end{figure}

A query whose part is absent should be flagged, not answered with the nearest part. The top similarity of a single encoder separates the 240 absent-part pictures from present ones at an AUROC of 0.83 to 0.90 (Fig.~\ref{fig:roc}b), but keeping 95\% of true matches rejects only 39 to 52\% of absent ones in the first round, and 52 to 58\% for SigLIP~2 in the second. Fusing SigLIP~2 and DINOv2 by per-query standardisation, the fusion that ranks best, removes the absolute level of the scores, so the AUROC falls from 0.90 to 0.77 and only 10 to 14\% of absent queries are rejected at the same recall. A logistic model over both encoders' top scores, their margins over the second part and whether they agree, cross-validated so that no part is in both training and testing, raises the AUROC from 0.902 to 0.942 and the share rejected at 95\% recall from 57.5\% to 62.5\%. The direction is clear, but rejection is not solved: some absent parts score inside the range of true matches on every signal tried. The fused score of the production search over CAD-file queries, a different rank fusion of pictures, part fingerprints and pieces, separates absent parts even worse (AUROC 0.42); it is analysed with the retrieval layer~\cite{pg3}.

\subsection{Real photographs}\label{sec:photos}
Table~\ref{tab:real} shows real photographs of real parts searched against renders of their CAD models. With the best encoder, the right T-LESS part is in the top five for 92\% of objects among the dataset's 30 parts (DINOv2 cut-out; interval 0.88 to 0.95; chance 16.7\%) and for 81 to 84\% among 430 parts (chance 1.2\%). For Topex, the fused encoders reach 0.600 first and 0.898 top five among 102 parts (chance of the top five 4.9\%) without training. Unsupervised domain adaptation trained on the dataset's renders reports 74.86\% mean class-wise first-place accuracy~\cite{ritter2023topex}; our first place is lower, but needs no training on the dataset.

\begin{table}[t]
\caption{Real photographs: hit@1 / hit@5 (library size in brackets). T-LESS: 6,637 objects in 1,000 photographs; Topex: 6,146 photographs.}
\label{tab:real}
\centering\small
\begin{tabular}{lccccc}
\toprule
 & \multicolumn{4}{c}{T-LESS} & Topex\\
\cmidrule(lr){2-5}
Encoder & Crop (30) & Cut-out (30) & Crop (430) & Cut-out (430) & (102)\\
\midrule
SigLIP 2 & 0.454 / 0.844 & 0.505 / 0.850 & 0.401 / 0.709 & 0.432 / 0.698 & 0.521 / 0.857\\
DINOv2-B & 0.491 / 0.867 & 0.609 / \textbf{0.919} & 0.461 / 0.815 & 0.523 / 0.809 & 0.543 / 0.854\\
CLIP B/32 & 0.397 / 0.795 & 0.475 / 0.846 & 0.357 / 0.715 & 0.433 / 0.734 & 0.397 / 0.743\\
Nomic v1.5 & 0.162 / 0.534 & 0.283 / 0.648 & 0.120 / 0.390 & 0.219 / 0.498 & 0.342 / 0.702\\
SigLIP 2 + DINOv2 & 0.549 / 0.900 & 0.637 / 0.912 & 0.510 / \textbf{0.844} & 0.557 / 0.806 & 0.600 / \textbf{0.898}\\
\bottomrule
\end{tabular}
\end{table}

\textbf{Visibility has the largest effect.} Among the 30 T-LESS parts, objects at least 90\% visible are found in the top five 94 to 98\% of the time (SigLIP~2 and DINOv2), objects 50 to 90\% visible 76 to 91\%, and objects less than half visible only 31 to 63\%, which mirrors the partial-view results on renders.

\textbf{Removing the background helps, except among distractors.} A cut-out beats a plain crop for DINOv2, CLIP and Nomic among the 30 parts ($p<10^{-22}$) but not for SigLIP~2 ($p=0.16$). Among 430 parts the gain disappears or reverses (fusion 0.844 for crops against 0.806 for cut-outs, $p=7\times10^{-19}$), because a cut-out on white looks more like the library's renders of other parts.

\textbf{First place is harder than the top five.} Hit@1 stays at 0.45 to 0.64 even where hit@5 exceeds 0.80: T-LESS contains families of near-identical objects, and Topex bearings and fittings that differ only in size, which no picture without scale can separate.

\subsection{Cluttered photographs without hand-drawn boxes}\label{sec:clutter}
\begin{figure}[t]
\centering
\includegraphics[width=\textwidth]{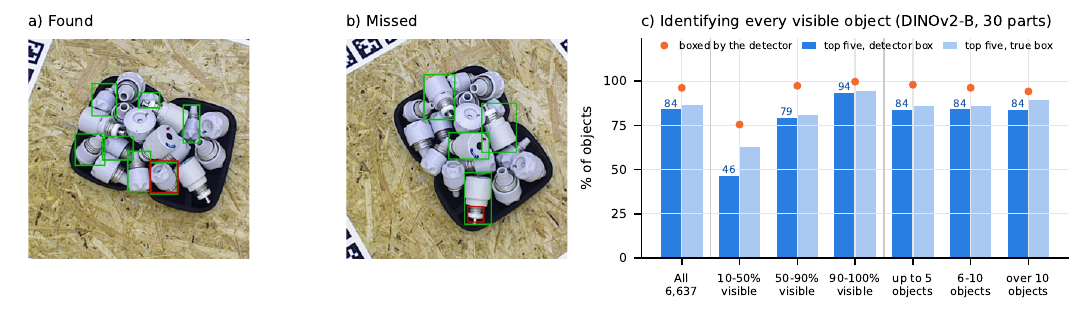}
\caption{Cluttered T-LESS photographs. (a, b) A found and a missed object (true box of the asked part green, best box red). (c) Identification of every visible object by visibility and clutter, with the detector's box and with the true box.}
\label{fig:clutter}
\end{figure}

Every crop above used the dataset's ground-truth box, which a user does not have. The open-vocabulary detector OWLv2 (base model, not trained on T-LESS) proposes boxes in the same 1,000 photographs from five generic prompts (``an object'', ``an industrial part'', ``a plastic part'', ``an electrical connector'', ``a mechanical component''), and every box is embedded with DINOv2 and searched among the 30 parts (Table~\ref{tab:clutter}, Fig.~\ref{fig:clutter}). The detector boxes 96.2\% of the 6,637 objects, and end to end the right part is in the top five for 84.0\%, 2.7 points below the true boxes (86.7\%; 333 objects against 154, $p<10^{-15}$). Most of the loss is in occluded objects. Clutter barely changes the end-to-end top five (83.8 to 84.1\% from photographs with up to 5 objects to those with more than 10), but the gap to the true box widens from 1.8 to 5.5 points as clutter grows. Finding where a named part is remains hard: the box most similar to the asked part covers one of its instances for only 31.6\% of the photo--part pairs in which the part is present.

\begin{table}[t]
\caption{Cluttered T-LESS photographs, DINOv2-B, 30 parts: share boxed, and top five (first) with the detector's box and with the true box.}
\label{tab:clutter}
\centering\small
\begin{tabular}{lrccc}
\toprule
Objects & Count & Boxed (IoU $\ge$ 0.5) & Detector's box & True box\\
\midrule
All & 6,637 & 96.2\% & \textbf{84.0\% (48.1)} & 86.7\% (49.2)\\
10 to 50\% visible & 778 & 75.4\% & 46.4\% (15.8) & 62.7\% (19.8)\\
50 to 90\% visible & 1,860 & 97.4\% & 79.3\% (36.1) & 80.7\% (36.8)\\
90 to 100\% visible & 3,999 & 99.7\% & 93.5\% (59.9) & 94.2\% (60.7)\\
In photographs with up to 5 objects & 1,470 & 98.0\% & 83.9\% (54.6) & 85.7\% (53.9)\\
With 6 to 10 objects & 3,791 & 96.3\% & 84.1\% (49.1) & 86.2\% (50.8)\\
With more than 10 objects & 1,376 & 94.2\% & 83.8\% (38.2) & 89.3\% (39.9)\\
\bottomrule
\end{tabular}
\end{table}

\subsection{Real 3D scans}\label{sec:scans}
\begin{figure}[t]
\centering
\includegraphics[width=0.6\textwidth]{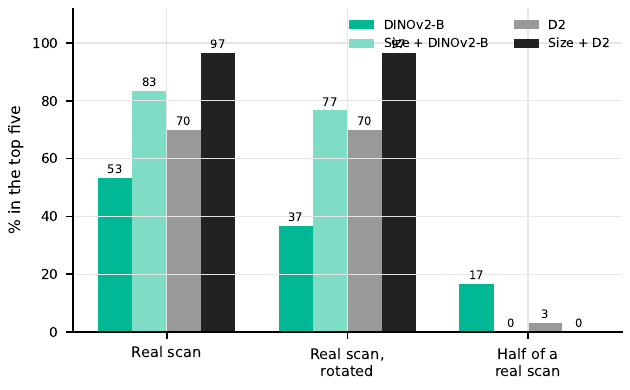}
\caption{30 real T-LESS scans among 2,030 parts: right part in the top five.}
\label{fig:scans}
\end{figure}

A scan is a mesh: it has no B-rep and no pieces, but it has a measurable size. The 30 T-LESS scans were searched among 2,030 parts with a size measured on the scan (a robust oriented box from the 1st to 99th percentile of 20,000 surface samples, 15\% tolerance), a D2 shape histogram~\cite{osada2002d2} and 12 rendered views (Fig.~\ref{fig:scans}). The measured size was within 3.9\% (median worst side) and kept the true part for 29 of 30 scans; size plus D2 put 29 scans in the top five (21 first), against 16 for DINOv2 alone (13 against 0, $p<10^{-3}$). D2 and the box do not depend on pose, while pictures do: rotating the scan cost DINOv2 17 points and size plus D2 nothing. Half of a scan defeats every method, because a fragment's size is not the part's. The one scan that size plus D2 misses is the one whose measured size was off by 15.8\%, just outside the tolerance. The 2,000 Zero-to-CAD parts have no real units, so they pass or fail the size filter by numerical coincidence (for one scan 40 parts pass, more than there are T-LESS objects); only the 29 other T-LESS objects test the filter as a real library would, so 30 scans show feasibility rather than a rate.

\subsection{A public benchmark: MCB}\label{sec:mcb}
The MCB test splits were rendered from 12 views and searched within each split, with no training, by the mean of the view vectors and by view-set matching (Table~\ref{tab:mcb}). The nearest neighbour is almost always of the right class (hit@1 0.96 on Dataset A), but whole classes are not gathered at the top of the list: view-set mAP 0.53 to 0.58 against 0.65 to 0.89 for methods trained on MCB's 46,980 training meshes (PointCNN 0.889, PointNet++ 0.794, MVCNN 0.657 on A)~\cite{kim2020mcb}. View-set matching beats the mean for every encoder. The comparison is approximate: the published methods are trained, and the metrics were re-implemented from MCB's definitions. Off-the-shelf encoders are good enough to find a near-identical part, which is what the pictures are for; category queries belong to metadata filters.

\begin{table}[t]
\caption{MCB test splits, zero-shot, 12 views (A: 68 classes, B: 25). Macro mAP and hit@1 are for view-set matching.}
\label{tab:mcb}
\centering\small
\begin{tabular}{lccccc}
\toprule
 & \multicolumn{2}{c}{A: mAP micro} & A: mAP & A: & B: mAP micro\\
Encoder & mean & view-set & macro & hit@1 & view-set\\
\midrule
SigLIP 2 & 0.568 & \textbf{0.583} & 0.472 & 0.956 & 0.529\\
Nomic v1.5 & 0.534 & 0.558 & 0.449 & 0.955 & \textbf{0.537}\\
DINOv2-B & 0.534 & 0.550 & 0.441 & 0.956 & 0.501\\
CLIP B/32 & 0.514 & 0.526 & 0.431 & 0.955 & 0.486\\
\bottomrule
\end{tabular}
\end{table}

\subsection{What storing pictures costs}\label{sec:storage}
Pictures dominate the storage of a searchable part: 12 views of 768 numbers take 36,960 bytes per part at 4 bytes per number plus 8 per vector, 70\% of all vector storage in the production schema~\cite{pg3}. Half precision is free: storing every picture vector as 16-bit floats changed no result by more than 0.001 for all four encoders and every test. Averaging the views into one vector per part is not free, although it would remove 92\% of the picture vectors. On MCB the mean costs only 1.1 to 2.4 mAP points on Dataset A, but on our library, for pictures from unseen angles (configuration B), one mean vector per part instead of the best of its pictures lowers the top five by 7.5 to 15.0 points (DINOv2-B 73.3 to 63.0\%, CLIP 80.6 to 65.6\%) and the no-match AUROC from 0.87--0.90 to 0.57--0.75, because a mean vector cannot match one particular view.

\subsection{Drawings: a pilot}\label{sec:draw}
Engineering drawings are not a supported input; we report a small pilot on reading their printed sizes. For 50 library parts, a three-view drawing with overall sizes in millimetres and hole callouts was generated from the exact B-rep, with a control that removes every number. Three open vision-language models read each drawing into JSON (Table~\ref{tab:draw}; a size counts as right within 0.5\% or 0.1\,mm). Digits are read well (every printed value appears in 92 to 100\% of answers), but depth and height, printed vertically beside different views, were swapped on 14 to 44\% of drawings, and without numbers no model got all three sizes right on any part. Matching the sorted triple of read sizes with the part's sorted box makes the swaps harmless. The drawings are generated, without title blocks, tolerances or scans, so this shows feasibility only; and the control repeats the main finding for drawings: size cannot be read from line work alone.

\begin{table}[t]
\caption{Pilot: reading 50 generated drawings (share of parts).}
\label{tab:draw}
\centering\small
\begin{tabular}{lcccc}
\toprule
 & All three & Values right & Depth and & Holes exact\\
Model & sizes right & on some axis & height swapped & (25 parts)\\
\midrule
Qwen2.5-VL 3B & 0.62 & 0.92 & 0.30 & 0.44\\
Qwen2.5-VL 7B & 0.56 & 1.00 & 0.44 & 0.36\\
Qwen3-VL 8B & \textbf{0.82} & 0.96 & \textbf{0.14} & \textbf{0.72}\\
\bottomrule
\end{tabular}
\end{table}

\section{Discussion}\label{sec:discussion}
\textbf{Most of the gap is due to viewpoint.} Open encoders find an unseen view drawn like the library almost always, and a picture from another renderer much less often; the per-view analysis puts most of the difference on angles the library never shows. Rendering the library from many angles is therefore the first fix. It does not remove the style gap: a renderer that drew none of the library still costs 25 points on rotated parts. Real T-LESS photographs, at 81 to 84\% top five among 430 parts with the best encoders, score about as well as pictures from unseen angles do among 400 (73 to 81\% for SigLIP~2, DINOv2 and CLIP in configuration B).

\textbf{Size has to come from CAD facts.} First place stays at 0.45 to 0.64 on real photographs even where the top five exceeds 0.80, because near-identical parts differ only in size. A rough size from the user or from a measurement, checked against the library's exact boxes, recovers it on rendered pictures (first place 0.586 to 0.868); the same filter was not tested on photographs. The scans and the drawing control make the same point from two other directions.

\textbf{Fused scores reject absent parts poorly.} Rank fusion and per-query standardisation discard the absolute similarity that is the only sign of a missing part; fusion should therefore re-rank a shortlist only after the no-match decision is made on raw similarities. Even then, rejection is the main open problem of this study.

\textbf{No configuration wins everywhere.} More angles help pictures from new angles but cost SigLIP~2 on blur; tiles double partial-view retrieval but cost small and cluttered pictures; auto-crop rescues small parts but picks up clutter; fusion ranks best but rejects worst. The data support a library of 30 angles in two styles plus tiles, SigLIP~2 for ranking and the no-match decision, auto-crop only for plain borders, fusion only after the no-match check, and a CAD size whenever one is available.

\textbf{Why production uses Nomic.} The production search~\cite{pg3} embeds pictures with Nomic Embed Vision v1.5, the weakest encoder in every test here. It was chosen when the service was built, before this study, because its image and text models share one space, so typed words can be searched against pictures, and because its int8 export runs on CPU workers. The study shows that SigLIP~2, which also has a text encoder, would rank pictures better and decide no-match queries better; replacing Nomic means re-embedding every view, and is the first change this study recommends for the service.

\section{Limitations}\label{sec:limits}
The 400-part library is generated (Zero-to-CAD) and its pictures are renders; the real-photograph results rest on two public datasets with 30 and 102 parts. The cluttered-photograph test used one encoder and 30 parts. The scan test has 30 objects. The second round's other-renderer queries share our renderer with the library from configuration B on, so the unseen-renderer loss is measured separately on rotated parts. Encoders were used frozen, at base size, and no encoder was fine-tuned on CAD renders, which could close more of the gap. The size fact was simulated. The MCB comparison uses re-implemented metrics and untrained encoders against trained methods. The drawings are generated and the pilot is small.

\section{Conclusion}
Open image encoders find CAD parts from pictures without training when the library is rendered from many angles and the query comes with a rough size: 97\% top five for pictures from unseen angles with a size, 92\% for real T-LESS objects among their 30 parts and 81--84\% among 430, 84\% in cluttered photographs with an open-vocabulary detector, and 90\% for real Topex photographs. The remaining gaps are an unseen rendering style, low visibility, identity among parts that differ only in size, and above all saying ``no close match''. A practical system should use pictures to rank parts by shape, use known sizes from the CAD library to separate parts that differ only in size, and decide whether the part is missing before fusing encoder scores.

\section*{Data Description}
Real data: T-LESS (\url{https://huggingface.co/datasets/bop-benchmark/tless}), Topex-Printer (\url{https://huggingface.co/datasets/ritterdennis/topex-printer}; CC BY-NC 4.0 licence), MCB (\url{https://github.com/stnoah1/mcb}) and the Fusion~360 Gallery (\url{https://github.com/AutodeskAILab/Fusion360GalleryDataset}; non-commercial research licence). Public generated data: Zero-To-CAD-100k (\url{https://huggingface.co/datasets/ADSKAILab/Zero-To-CAD-100k}). Generated for this work with fixed seeds and not published online: our renders and half-part tiles, the picture changes, the cut halves, the 50 drawings and the simulated size facts.

\section*{Use of AI Tools}
An AI assistant (Claude, Anthropic) was used to write analysis code and notebooks, to draft and edit text, to check reported numbers against the stored results, and to check references against arXiv, Crossref and publishers' pages. The authors reviewed the code, the results and the text, and take responsibility for the paper.

\bibliographystyle{IEEEtran}
\bibliography{refs}

@misc{ataei2026zerotocad, author={M. Ataei and F. Askari and K. Rahimi Malekshan and P. K. Jayaraman}, title={Zero-to-{CAD}: Agentic synthesis of interpretable {CAD} programs at million-scale without real data}, year={2026}, note={arXiv:2604.24479}}

@inproceedings{su2015mvcnn, author={H. Su and S. Maji and E. Kalogerakis and E. Learned-Miller}, title={Multi-view convolutional neural networks for {3D} shape recognition}, booktitle={Proc. IEEE ICCV}, pages={945--953}, year={2015}}

@misc{pulli2026oscar, author={T. Pulli and others}, title={{OSCAR}: Open-set {CAD} retrieval from a language prompt and a single image}, year={2026}, note={arXiv:2601.07333}}

@inproceedings{radford2021clip, author={A. Radford and others}, title={Learning transferable visual models from natural language supervision}, booktitle={Proc. ICML}, series={PMLR}, volume={139}, pages={8748--8763}, year={2021}}

@misc{ilharco2021openclip, author={G. Ilharco and others}, title={{OpenCLIP}}, howpublished={Software, version 0.1, Zenodo}, year={2021}, note={doi: 10.5281/zenodo.5143773}}

@inproceedings{schuhmann2022laion, author={C. Schuhmann and others}, title={{LAION-5B}: An open large-scale dataset for training next generation image-text models}, booktitle={Proc. NeurIPS Datasets and Benchmarks}, pages={25278--25294}, year={2022}}

@misc{tschannen2025siglip2, author={M. Tschannen and others}, title={{SigLIP} 2: Multilingual vision-language encoders with improved semantic understanding, localization, and dense features}, year={2025}, note={arXiv:2502.14786}}

@article{oquab2023dinov2, author={M. Oquab and others}, title={{DINOv2}: Learning robust visual features without supervision}, journal={Trans. Machine Learning Research}, year={2024}, url={https://openreview.net/forum?id=a68SUt6zFt}}

@misc{nussbaum2024nomic, author={Z. Nussbaum and B. Duderstadt and A. Mulyar}, title={Nomic Embed Vision: Expanding the latent space}, year={2024}, note={arXiv:2406.18587}}

@inproceedings{hodan2017tless, author={T. Hoda{\v{n}} and others}, title={{T-LESS}: An {RGB-D} dataset for {6D} pose estimation of texture-less objects}, booktitle={Proc. IEEE WACV}, pages={880--888}, year={2017}}

@article{orthocad2026, author={S. N. Mahajan and K. {Krishna M.} and R. Muthuganapathy}, title={{OrthoCAD-322K}: A cross-modal approach for retrieving {3D} {CAD} models from orthographic views using a graph-based framework on a developed large-scale dataset}, journal={Computers \& Graphics}, volume={132}, pages={104357}, year={2025}}

@article{manda2021cadsketchnet, author={B. Manda and others}, title={{CADSketchNet}: An annotated sketch dataset for {3D} {CAD} model retrieval with deep neural networks}, journal={Computers \& Graphics}, volume={99}, pages={100--113}, year={2021}}

@inproceedings{ritter2023topex, author={D. Ritter and others}, title={{CAD} models to real-world images: A practical approach to unsupervised domain adaptation in industrial object classification}, booktitle={Machine Learning and Principles and Practice of Knowledge Discovery in Databases: ECML PKDD 2023 Workshops}, series={Communications in Computer and Information Science}, publisher={Springer}, address={Cham}, pages={399--415}, year={2025}, note={doi: 10.1007/978-3-031-74640-6\_33}}

@misc{alam2024gencad, author={M. F. Alam and F. Ahmed}, title={{GenCAD}: Image-conditioned computer-aided design generation with transformer-based contrastive representation and diffusion priors}, year={2024}, note={arXiv:2409.16294}}

@article{yang2021ood, author={J. Yang and K. Zhou and Y. Li and Z. Liu}, title={Generalized out-of-distribution detection: A survey}, journal={Int. J. Computer Vision}, volume={132}, number={12}, pages={5635--5662}, year={2024}}

@inproceedings{kim2020mcb, author={S. Kim and {H.-G.} Chi and X. Hu and Q. Huang and K. Ramani}, title={A large-scale annotated mechanical components benchmark for classification and retrieval tasks with deep neural networks}, booktitle={Proc. ECCV}, pages={175--191}, year={2020}}

@article{osada2002d2, author={R. Osada and T. Funkhouser and B. Chazelle and D. Dobkin}, title={Shape distributions}, journal={ACM Trans. Graphics}, volume={21}, number={4}, pages={807--832}, year={2002}}

@misc{valverde2026blueprint2cad, author={A. Valverde and others}, title={{Blueprint2CAD}: Benchmarking foundation models on engineering drawing-to-{CAD} render correspondence}, year={2026}, note={arXiv:2611.02433}}

@article{willis2021fusion, author={K. D. D. Willis and others}, title={{Fusion 360 Gallery}: A dataset and environment for programmatic {CAD} construction from human design sequences}, journal={ACM Trans. Graphics}, volume={40}, number={4}, year={2021}}

@inproceedings{minderer2023owlv2, author={M. Minderer and A. Gritsenko and N. Houlsby}, title={Scaling open-vocabulary object detection}, booktitle={Proc. NeurIPS}, pages={72983--73007}, year={2023}}

@misc{pg1, author={V. Bhatnagar and J. Basak and D. Guha}, title={Exact-geometry retrieval of mechanical parts from {B-rep} {CAD} files}, year={2026}, note={Companion preprint, posted with this paper}}

@misc{pg3, author={V. Bhatnagar and J. Basak and D. Guha}, title={{PartGround}: A retrieval layer for retrieval-augmented generation over {CAD} libraries}, year={2026}, note={Companion paper, in preparation}}

\appendix
\section{Experiments and Stored Runs}\label{app:runs}
Each result traces to a stored run with its code, inputs, seeds and outputs (Table~\ref{tab:runs}). The identifiers are shared by the three companion papers: one run can hold several experiments, so the same identifier can appear in more than one paper (R020, R022, R023 and R026 also hold tests reported in~\cite{pg1}).

\begin{table}[h]
\caption{Sections and the stored runs behind them.}
\label{tab:runs}
\centering\small
\begin{tabular}{p{11.2cm}l}
\toprule
Result & Runs\\
\midrule
First round, four encoders (Table~\ref{tab:round1}) & R002\\
Second round, configurations A to F (Table~\ref{tab:round2}, Figs.~\ref{fig:perview}--\ref{fig:roc}) & R003\\
Real photographs (Table~\ref{tab:real}) & R004\\
Size for pictures; learned no-match combination (Table~\ref{tab:size}) & R005\\
MCB (Table~\ref{tab:mcb}) & R006\\
Drawing pilot (Table~\ref{tab:draw}) & R007\\
Real scans (Fig.~\ref{fig:scans}) & R015\\
Picture storage & R020\\
Cluttered photographs with a detector (Table~\ref{tab:clutter}) & R021\\
Half parts, pictures with size, 19,995 parts & R022\\
Unseen renderer, Zero-to-CAD; Fusion 360 & R023; R026\\
\bottomrule
\end{tabular}
\end{table}

\end{document}